\documentclass[10pt,twocolumn,letterpaper]{article}

\usepackage[pagenumbers]{cvpr}
\newcommand{\myparagraph}[1]{\vspace{1mm}\noindent{\bf #1}}
\DeclareRobustCommand{\rev}[1]{#1}

\usepackage{multirow}
\newcommand{\same}{\textsc{uniform}}
\newcommand{\multi}{\textsc{mixed}}
\usepackage{colortbl}
\definecolor{adaptedteal}{HTML}{44AA99}
\colorlet{reachbg}{adaptedteal!22}
\newcommand{\reach}{\cellcolor{reachbg}}
\newcommand{\reachtext}[1]{{\setlength{\fboxsep}{1pt}\colorbox{reachbg}{#1}}}

\newcommand{\sameMath}{\mathrm{uniform}}
\newcommand{\multiMath}{\mathrm{mixed}}
\newcommand{\omegaModel}{VGGT-$\Omega$}
\newcommand{\piModel}{$\pi^3$}

\usepackage[T1]{fontenc}
\AtBeginDocument{\hypersetup{hypertexnames=true}}
\usepackage{cuted}
\usepackage{capt-of}

\definecolor{cvprblue}{rgb}{0.21,0.49,0.74}
\usepackage[pagebackref,breaklinks,colorlinks,allcolors=cvprblue]{hyperref}

\def\confName{CVPR}
\def\confYear{2027}

\title{Light Shouldn't Distort Geometry in Feed-Forward 3D Reconstruction}

\author{
Chanyoung Kim$^{1}$\quad Donghyun Kim$^{1, 2}$\quad Yilin Xu$^{1}$ \quad Jooyoung Yoo$^{1}$\\
Shengze Wang$^{3}$ \quad Joon-Seok Kim$^{1}$ \quad Youngjoong Kwon$^{1}$\\
$^{1}$Emory University\quad $^{2}$Yonsei University\quad $^{3}$NVIDIA
}

\begin{document}
\maketitle
\begin{abstract}
Multi-view 3D reconstruction models should ideally recover the underlying scene geometry regardless of lighting.
However, varying illumination across views severely distorts the 3D geometry predicted by feed-forward models, even when the scene and camera poses remain fixed.
Where does this geometric invariance break down? To find out, we systematically analyze how varying illumination affects geometry accuracy across recent feed-forward 3D reconstruction models.
Across these models, we find that specific global attention layers are highly sensitive to illumination changes, shifting attention away from corresponding regions across views. Surprisingly, restoring patch queries, keys, and values in a single global attention layer can repair severely degenerate reconstructions, closing 76--88\% of the camera pose accuracy gap on LightCity.
\let\thefootnote\relax\footnote{\scriptsize{Project Page:~\url{https://kochanha.github.io/light-geometry/}}}
Building on these findings, we train lightweight adapters in the illumination-sensitive global attention layers while keeping the backbones frozen.
The resulting models substantially narrow the camera pose gap to uniform illumination across all four backbones, improve depth and point map accuracy even where these are never supervised, and generalize well to unseen datasets.

\end{abstract}

\begin{figure}[t]
\centering
\includegraphics[width=\linewidth]{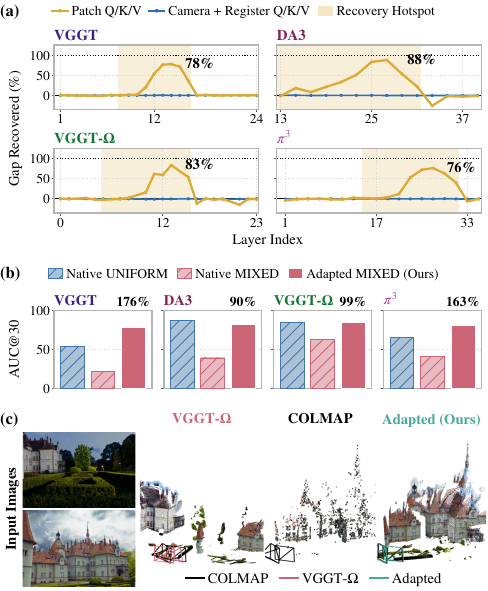}
\caption{\textbf{Keeping 3D reconstruction consistent across changing light.}
(a) \textbf{Diagnosis:} Given identical views under consistent (\same) and varying (\multi) lighting on LightCity~\cite{wang2025lightcity}, copying a single {global attention} layer's patch Q/K/V from \same\ to \multi\ inside the \emph{recovery hotspot} (shaded) recovers 76--88\% of the pose drop.
(b) \textbf{Repair:} Lightweight patch Q/K/V adapters in each frozen model's recovery hotspot boost \multi\ pose accuracy, approaching or exceeding native \same\ accuracy (labels give the gap recovered).
(c) \textbf{Qualitative:} For a palace at dusk and midday, native \omegaModel\ \cite{wang2026vggtomega} builds two copies with flawed poses, whereas the adapted model recovers one coherent reconstruction with COLMAP-aligned cameras.
}
\label{fig:teaser}
\end{figure}

\section{Introduction}
\label{sec:intro}

\begin{figure*}[t]
\centering
\includegraphics[width=\textwidth]{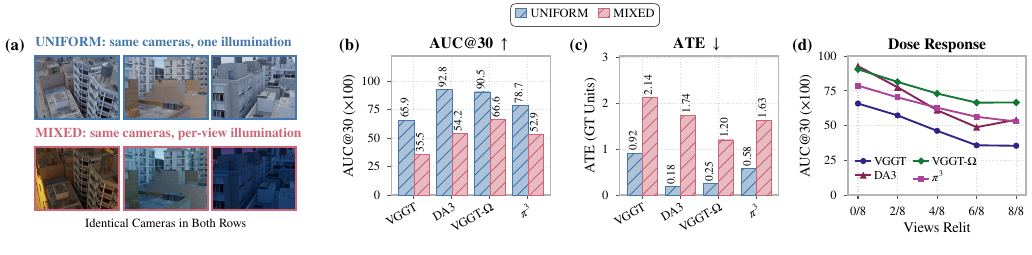}
\vspace{-20pt}
\caption{\textbf{Illumination variation degrades pose at fixed cameras.} (a) \same\ and \multi\ groups differ only in lighting. (b, c) AUC@30 and ATE of four backbones~\cite{wang2025vggt,lin2026da3,wang2026vggtomega,wang2026pi3} on LightCity~\cite{wang2025lightcity} diagnostic groups. (d) AUC@30 falls as more views are relit.
}
\label{fig:problem}
\end{figure*}

Monet painted the fa\c{c}ade of Rouen Cathedral repeatedly at different times and under changing light. Across the series, the cathedral appears pale and bluish in some paintings and warm and glowing in others, yet we effortlessly recognize the same underlying structure. Since illumination alters appearance without changing physical geometry, 3D reconstruction should ideally remain consistent across lighting conditions. However, recent feed-forward 3D reconstruction models~\cite{wang2025vggt,lin2026da3,wang2026vggtomega,wang2026pi3} fail to maintain this geometric consistency under varying illumination.

These feed-forward models~\cite{wang2025vggt,lin2026da3,wang2026vggtomega,wang2026pi3} estimate geometry (i.e., camera poses, depth, and point maps) in a single forward pass, \rev{building on pairwise~\cite{wang2024dust3r,leroy2024mast3r} and memory-based~\cite{wang2025spann3r,wang2025cut3r,cabon2025must3r} predictors to} promise rapid reconstruction from casually captured photographs. In practice, such unconstrained photo collections often span different times or capture sessions, introducing variations in sunlight, shadows, and exposure~\cite{sattler2018benchmarking,li2026longtail,zhang2026wildsplat,gupta2026genwildsplat,furutani2026wild3r}. When faced with these lighting changes, existing models break down.
For instance, the two photographs in \cref{fig:teaser}(c) show the same palace under different illumination. Yet VGGT-$\Omega$~\cite{wang2026vggtomega} duplicates it in its point map and predicts camera poses inconsistent with COLMAP~\cite{schoenberger2016sfm,schoenberger2016mvs}.

Prior work documents reconstruction failures under varying illumination~\cite{liu2025realx3d,bratulic2025geometric,furutani2026wild3r} and explores lighting-augmented training~\cite{furutani2026wild3r,gupta2026genwildsplat}. To rigorously isolate these effects, we evaluate four recent feed-forward 3D backbones~\cite{wang2025vggt,lin2026da3,wang2026vggtomega,wang2026pi3} using inputs with identical scene geometry, camera trajectories, and view order under uniform or mixed illumination (\cref{fig:problem}(a)). Measuring how faithfully the models recover geometry reveals a consistent vulnerability. Across all tested backbones, lighting variation consistently degrades geometry accuracy (\cref{fig:problem}(b)).

Yet, the internal mechanisms driving this degradation remain unexplored. In this work, we carefully look inside these models to answer a fundamental question: \emph{which illumination-induced changes in internal representations actually corrupt the geometry they predict?}

If lighting variation corrupts geometry at specific stages of processing rather than uniformly across the network, then restoring clean representations at those critical stages should recover prediction accuracy. Following this intuition, we perform layer-wise swaps from the paired uniform-illumination run into the mixed-illumination run, one layer at a time. A single swap within a narrow band of layers reverses most of the geometric degradation, whereas swaps elsewhere yield little gain or even degrade performance further.
We term this narrow layer band a \emph{recovery hotspot}, whose location varies across models.

Within these hotspots, why does geometric reasoning fail? Although camera tokens directly predict poses, restoring their clean queries, keys, and values (Q/K/V) does almost nothing to fix pose errors. Instead, the failure stems from disrupted cross-view patch matching within global attention, which exchanges information across views. Under mixed illumination, this attention shifts weight away from true geometric correspondences, blinding the model to consistent 3D structure. Consequently, restoring only the image-patch Q/K/V in a \emph{single} hotspot global attention layer repairs this cross-view exchange and closes 76--88\% of the pose accuracy gap on LightCity~\cite{wang2025lightcity}.

Building on these findings, we introduce lightweight \emph{patch-attention adapters} that modify patch Q/K/V only within each frozen backbone's recovery hotspot, processing mixed-illumination inputs directly at inference without extra priors. On LightCity~\cite{wang2025lightcity} and SK3D~\cite{voynov2023multisensor}, these adapters bring pose accuracy close to or above the native uniform-illumination baseline, as illustrated for LightCity in \cref{fig:teaser}(b). Notably, this hotspot-only adaptation compares favorably with both full fine-tuning and adapting all attention layers, despite updating only a tiny fraction of parameters. Even beyond the directly supervised objectives, the adapters improve downstream geometric predictions, boosting LightCity depth and overall point map accuracy while generalizing well to unseen domains~\cite{sattler2018benchmarking, schops2017multi,furutani2026wild3r,zhou2018stereo}.

\myparagraph{Contributions.} Our main contributions are as follows:
\begin{itemize}
    \item We systematically analyze illumination sensitivity across four feed-forward 3D models via paired relighting and internal restoration with the scene and cameras fixed.
    \item We identify model-specific \emph{recovery hotspots}, where mixed illumination diverts global attention from cross-view correspondences and single-layer patch Q/K/V restoration closes 76--88\% of the pose gap.
    \item We show that lightweight adapters confined to recovery hotspots {substantially narrow the gap to uniform illumination}, often outperforming full fine-tuning or all-site adaptation with fewer parameters while improving camera poses, depth, and point maps across diverse datasets.
\end{itemize}

\section{Related Work}
\label{sec:related}

\myparagraph{Feed-Forward Multi-View Reconstruction.}
\rev{Classical SfM and multi-view stereo optimize each scene~\cite{snavely2006photo,schoenberger2016sfm,schoenberger2016mvs,pan2024glomap}, as does the differentiable VGGSfM~\cite{wang2024vggsfm}.} Feed-forward models \rev{instead} predict geometry directly from images. DUSt3R~\cite{wang2024dust3r} regresses pairwise point maps in a shared frame, MASt3R\rev{~\cite{leroy2024mast3r}} adds dense descriptors for \rev{matching}, and Fast3R~\cite{yang2025fast3r} and MV-DUSt3R+~\cite{tang2025mvdust3r} extend prediction to multiple views jointly. Among our backbones, VGGT~\cite{wang2025vggt} alternates frame-wise and global self-attention, DA3~\cite{lin2026da3} adopts a depth-ray representation, \omegaModel\ \cite{wang2026vggtomega} retains global attention while using register attention in selected layers, and \piModel\ \cite{wang2026pi3} is permutation equivariant over input views. Despite their architectural and representational differences, all four exchange cross-view information through attention~\cite{vaswani2017attention}, providing a common basis for analyzing illumination sensitivity and targeted adaptation.

\myparagraph{Illumination and Appearance Variation.}
Prior work studies illumination through robustness evaluation and appearance modeling. On the evaluation side, RealX3D~\cite{liu2025realx3d} tests pose robustness under physically captured low-light and shutter-induced cross-view exposure shifts, while Bratuli\'{c} et al.~\cite{bratulic2025geometric} use Blender-rendered ShapeNet pairs to show higher VGGT epipolar failure rates under single-view rather than two-view lighting or color changes. On the modeling side, NeRF-W~\cite{martinbrualla2021nerfw} captures per-image appearance for unconstrained novel-view synthesis, and GenWildSplat~\cite{gupta2026genwildsplat} and WildSplatter~\cite{fujimura2026wildsplatter} bring this into feed-forward reconstruction. Although Wild3R~\cite{furutani2026wild3r} fine-tunes VGGT-based AnySplat~\cite{jiang2025anysplat} under random HDRI per-view lighting with frozen depth and camera heads, it only evaluates rendering quality and overlooks geometric accuracy. Instead, we use controlled relighting and internal feature restoration to locate recoverable illumination-induced geometric errors, guiding lightweight adapter placement in each backbone and validating them under captured lighting changes.

\myparagraph{Internal Evidence and Adaptation.}
Internal representations can support correspondence estimation and view selection. ZeroCo~\cite{an2025zeroco} extracts correspondences from cross-attention in cross-view completion models, while RobustVGGT~\cite{han2026robustvggt} uses internal attention or feature similarity for training-free outlier-view rejection. Activation patching~\cite{zhang2024activation} and interchange interventions~\cite{geiger2021causal} test how replacing internal representations affects model outputs. Meanwhile, bottleneck adapters~\cite{houlsby2019parameter} and AdaptFormer~\cite{chen2022adaptformer} enable parameter-efficient tuning of pretrained models, and Fin3R~\cite{ren2025fin3r} adapts reconstruction models using monocular geometry distillation. We bridge internal diagnosis and adaptation by applying causal interventions to measure geometric recovery under illumination shifts, using this restoration evidence to guide adapter placement.

\section{How Mixed Illumination Breaks Geometry}

\label{sec:diagnosis}

In this section, we study how mixed illumination degrades predicted geometry (camera poses, depth, and point maps)~\cite{wang2025vggt} and where restoring internal representations recovers accuracy. On LightCity~\cite{wang2025lightcity}, mixed illumination degrades all three outputs across all four backbones, most severely in camera pose (see supplementary).
We therefore focus on camera pose, which directly measures relative view registration and is most sensitive to illumination shifts.  Our pose analysis below extends directly to depth and point maps, as shown in the supplementary.
After measuring pose degradation (\cref{sec:problem}), we ask three questions. Which layers recover pose (\cref{sec:oracle})? Does recovery come from the MLP, camera or register tokens, or patch attention (\cref{sec:component})? What changes global attention (\cref{sec:attention_native})?

\begin{figure}[t]
\centering
\includegraphics[width=\linewidth]{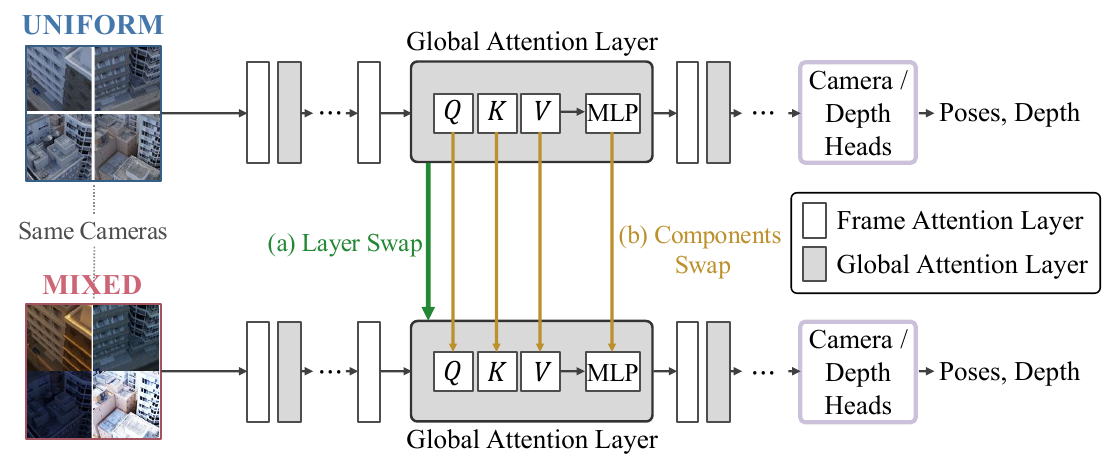}
\caption{\textbf{{Swaps from the \same\ run show where pose can be recovered.}} Paired runs use the same cameras. We copy (a) one layer's residual update or (b) a single component (e.g., MLP or Q/K/V) of that layer from the \same\ run into the \multi\ run.
}
\label{fig:swap}
\end{figure}

\subsection{Does Mixed Illumination Hurt Performance?}
\label{sec:problem}
We measure how mixed illumination changes the predicted camera poses while the scene and cameras stay fixed.

\myparagraph{Backbones.} We diagnose VGGT-1B, Depth Anything 3 (DA3-GIANT-1.1), VGGT-$\Omega$ 1B/512, and original $\pi^3$. All four backbones contain two types of attention layers. Global attention layers exchange information across views, and frame attention layers operate within each view.

\begin{figure*}[t]
\centering
\includegraphics[width=\textwidth]{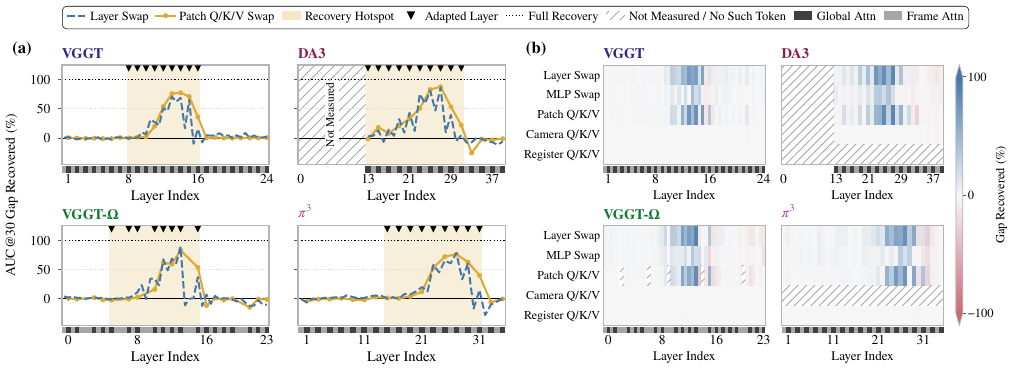}
\vspace{-20pt}
\caption{\textbf{Single patch Q/K/V restoration closes most of the pose gap at model-specific \emph{recovery hotspots}.}
(a) Pose gap recovered by layer and patch Q/K/V swaps on LightCity~\cite{wang2025lightcity}, from 0\% (native \multi) to 100\% (native \same). Shading marks the \emph{recovery hotspot}, and triangles mark the global attention layers that carry adapters.
(b) Patch Q/K/V restoration recovers most of the gap, MLP swaps help slightly, and camera and register tokens have little effect. Frame attention layers recover much less than global ones.
}
\label{fig:diagnosis}
\end{figure*}

\myparagraph{Isolating Illumination Changes.}
To isolate the effect of illumination, we use LightCity~\cite{wang2025lightcity}, which renders the same urban camera paths under realistic outdoor sky maps as in \cref{fig:problem}(a).
This allows us to vary lighting while keeping scene geometry, cameras, view order, and preprocessing identical.
Each group is rendered under two conditions:
\begin{itemize}
    \item \textbf{\same:} All views share a single environment map.
    \item \textbf{\multi:} Each view uses a different environment map, varying light direction, shadows, and brightness.
\end{itemize}
We diagnose the native model on paired \same\ and \multi\ inputs across 40 diagnostic groups, with eight views each sharing identical underlying scene geometry.

\myparagraph{Metrics.} We report two pose metrics and one recovery measure, with full definitions in \rev{the} supplementary \rev{material}.
\begin{itemize}
    \item \textbf{AUC@$N$}~\cite{wang2025vggt} is the area under the accuracy curve of relative-pose errors up to $N^\circ$ over all view pairs. It needs \rev{no} alignment \rev{or} scale, \rev{and} higher is better\rev{. A} pair with an undefined translation counts as a failure. We use $N=30$ as our main metric and $N\in\{5,10\}$ for stricter tests.
    \item \textbf{ATE}~\cite{sturm2012benchmark} is the root mean square error of the camera centers after a similarity alignment with scale, rotation, and translation~\cite{umeyama1991least}. It measures the global camera layout in GT units, and lower is better.
    \item \textbf{Recovery} is the percentage of the AUC@30 gap closed by an intervention, $\mathrm{Recovery}=100\,(a_{\mathrm{swap}}-a_{\multiMath})/(a_{\sameMath}-a_{\multiMath})$, where $a$ is averaged per group within each area and then equally across areas. Native \multi\ and \same\ correspond to 0\% and 100\%, respectively. Values remain unclipped, meaning they can fall below 0\% or exceed 100\%.
\end{itemize}

\myparagraph{Observation.}
Mixed illumination substantially degrades camera pose accuracy across all four backbones.
As shown in \cref{fig:problem}(b), mean AUC@30 drops to 54--74\% of its \same\ level, with degradation in every area.
The ATE results in \cref{fig:problem}(c) further reveal errors in the global camera layout, increasing at least twofold for every backbone and nearly tenfold for DA3.
\cref{fig:problem}(d) shows that pose accuracy generally declines as more views are relit, from zero to all eight.
To trace the root cause, we next examine where geometric reasoning fails inside each network.

\subsection{Which Layers Enable Performance Recovery?}
\label{sec:oracle}

\cref{sec:problem} shows that camera pose estimation degrades when illumination changes across views. Does this failure stem from a network-wide breakdown, or is it concentrated within specific bottleneck layers? We hypothesize that if particular layers drive this degradation, restoring their clean computation from the paired \same\ run into the \multi\ run should suffice to recover camera pose.

\myparagraph{Layer Swap.} To test this intuition, we adapt activation patching~\cite{meng2022rome,zhang2024activation} and transfer a single layer's residual update from the native \same\ run into the paired \multi\ run (\cref{fig:swap}(a)). For layer $l$ with input $x_l$ and output $y_l$, we define $\Delta_l^{\sameMath}=y_l^{\sameMath}-x_l^{\sameMath}$ and set $y_l^{\mathrm{swap}}=x_l^{\multiMath}+\Delta_l^{\sameMath}$. This replaces the layer's attention and MLP contributions for all tokens while retaining the \multi\ input and skip path. We apply this single-layer intervention to both layer types to pinpoint where pose recovery occurs.

\myparagraph{Observation.}
Pose recovery (\cref{fig:diagnosis}(a) blue dashed line) is tightly localized to a narrow, model-specific band of layers across all four backbones, which we term the \emph{recovery hotspot}. Restoring layers outside this band yields negligible gains, whereas restoring a single layer at its peak bridges most of the pose accuracy gap between \multi\ and \same. Within these hotspots, global attention layers consistently drive much stronger recovery than frame attention layers, prompting us to pinpoint which specific components inside each layer contribute this restoration.

\begin{figure}[t]
\centering
\includegraphics[width=\linewidth]{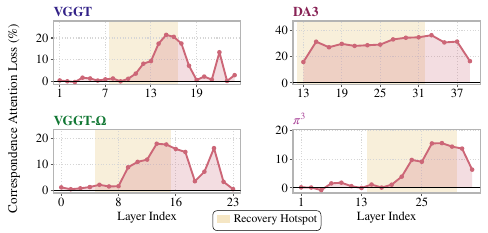}
\caption{\textbf{Mixed illumination distracts global attention from true correspondences.}
Compared to \same, \multi\ reduces the share of attention reaching sparse SfM correspondence neighborhoods across layers on LightCity~\cite{wang2025lightcity}. Higher values indicate more severe attention loss relative to \same.}
\label{fig:attention_native}
\end{figure}

\begin{figure*}[t]
\centering
\includegraphics[width=\textwidth]{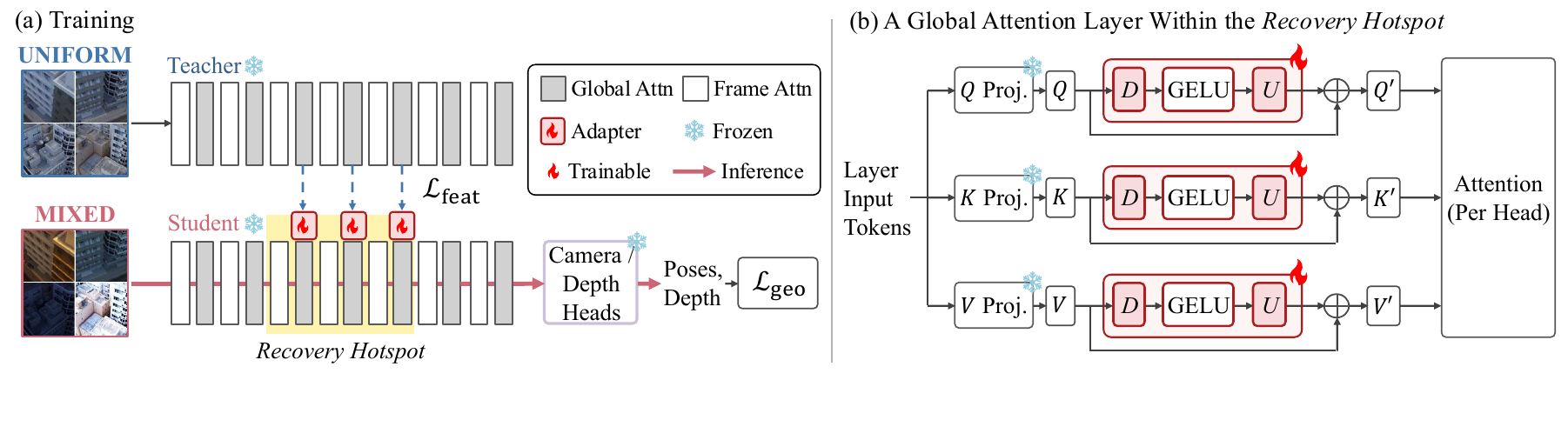}
\vspace{-35pt}
\caption{\textbf{Patch-attention adapters.} (a) The \same\ run of the frozen backbone is the teacher and the \multi\ run is the student. Only global attention layers in the \emph{recovery hotspot} (yellow) carry trainable adapters (red), which match the teacher's patch Q/K/V and predict the GT poses and depth. (b) In an adapted layer, the adapter (flame) adds a residual to the patch Q, K, and V.
}
\label{fig:method}
\end{figure*}

\subsection{Which Modules or Tokens Matter?}
\label{sec:component}
The layer swap in \cref{sec:oracle} replaces the entire layer's residual update, making it unclear which components (e.g., attention vs.\ MLP) drive recovery. We isolate three components in both frame and global attention layers
(\cref{fig:swap}(b)):
\begin{itemize}
    \item \textbf{MLP swap:} replaces the MLP residual update alone.
    \item \textbf{Patch Q/K/V swap:} replaces only patch-token Q/K/V, leaving other tokens' Q/K/V unchanged.
    \item \textbf{Camera/register Q/K/V swap:} separately replaces only camera- or register-token Q/K/V.
\end{itemize}

\myparagraph{Observation.}
\cref{fig:diagnosis}(b) reveals that patch Q/K/V are the primary drivers of pose recovery across all four backbones. Remarkably, restoring patch Q/K/V in a single global attention layer, a small part of the network, recovers 76--88\% of the pose accuracy gap at its peak. In contrast, MLP swaps, which transform each token independently, provide only partial gains, and camera or register Q/K/V swaps yield near-zero recovery. Frame attention layers, which exchange information only within each view, also show less recovery than global attention layers, highlighting the importance of cross-view information exchange. The yellow curves in \cref{fig:diagnosis}(a) further show that patch Q/K/V recovery closely follows the layer-swap trends, peaking within each \emph{recovery hotspot}.
We next examine how mixed illumination changes global patch attention.

\subsection{How Does Global Patch Attention Fail?}
\label{sec:attention_native}

The strong pose recovery from patch Q/K/V swaps raises a natural question. Does mixed illumination hurt correspondence matching across views?
To answer this, we compare native global attention under \same\ and \multi\ on LightCity.
Specifically, for each query patch with a structure-from-motion (SfM) correspondence, we measure the share of target-view attention concentrated within the $3\times3$ patch neighborhood around the SfM match.

\myparagraph{Observation.}
Mixed illumination misdirects cross-view attention away from true correspondences rather than suppressing overall cross-view interaction. While the total attention allocated to other views remains nearly unchanged, the share reaching SfM-matched regions drops sharply under \multi\ relative to \same\ (\cref{fig:attention_native}). In VGGT, \omegaModel, and \piModel, this loss peaks around their \emph{recovery hotspots}, whereas DA3 suffers broad degradation across all measured layers. Moreover, more severe correspondence-attention loss correlates with greater pose degradation (see supplementary). This attention misdirection explains why restoring patch-token Q/K/V effectively recovers pose, directly motivating our hotspot-guided adaptation (\cref{sec:method}).

\section{Patch-Attention Adapters}
\label{sec:method}

\cref{sec:diagnosis} shows that mixed-illumination pose degradation is localized to the patch Q/K/V of global attention layers within each backbone's \emph{recovery hotspot}, where restoring them recovers most of the pose gap.
We leverage this observation with lightweight \emph{patch-attention adapters} that add low-rank residuals to these projections while keeping the backbone frozen (\cref{fig:method}), recovering pose, depth, and point maps (\cref{sec:outcomes}).
Below, we describe \textbf{(I)} which global attention layers to adapt, \textbf{(II)} how to modify their patch Q/K/V, and \textbf{(III)} how to train the adapters.

\begin{table*}[t]
\centering
\caption{\textbf{Adapters recover camera pose accuracy under mixed illumination.} We evaluate pose estimation on the training domains LightCity~\cite{wang2025lightcity} and SK3D~\cite{voynov2023multisensor}. Higher AUC and lower ATE (GT units $\times100$) are better. \textbf{Bold} marks the better of native and adapted under \multi, and \reachtext{shading} marks adapted \multi\ at or beyond native \same.
}
\label{tab:results}
\footnotesize

\setlength{\tabcolsep}{2pt}\renewcommand{\arraystretch}{0.9}
\begin{tabular*}{\textwidth}{@{\extracolsep{\fill}}c l ccc ccc ccc ccc@{}}
\toprule
 & & \multicolumn{3}{c}{ATE$\downarrow$} & \multicolumn{3}{c}{AUC@5$\uparrow$} & \multicolumn{3}{c}{AUC@10$\uparrow$} & \multicolumn{3}{c}{AUC@30$\uparrow$} \\
\cmidrule(lr){3-5}\cmidrule(lr){6-8}\cmidrule(lr){9-11}\cmidrule(lr){12-14}
 & & \same & \multicolumn{2}{c}{\multi} & \same & \multicolumn{2}{c}{\multi} & \same & \multicolumn{2}{c}{\multi} & \same & \multicolumn{2}{c}{\multi} \\
\cmidrule(lr){4-5}\cmidrule(lr){7-8}\cmidrule(lr){10-11}\cmidrule(lr){13-14}
 & Model & Native & Native & Adapted & Native & Native & Adapted & Native & Native & Adapted & Native & Native & Adapted \\
\midrule
\multirow{4}{*}{\rotatebox[origin=c]{90}{LightCity}} & VGGT~\cite{wang2025vggt} & 108.3 & 214.5 & \reach \textbf{62.5} & 17.2 & 4.8 & \reach \textbf{41.1} & 32.1 & 10.3 & \reach \textbf{60.6} & 54.1 & 21.4 & \reach \textbf{78.9} \\
 & DA3~\cite{lin2026da3} & 27.2 & 154.7 & \textbf{57.0} & 60.0 & 16.0 & \textbf{59.9} & 73.9 & 24.8 & \textbf{71.6} & 87.2 & 39.1 & \textbf{82.6} \\
 & \omegaModel~\cite{wang2026vggtomega} & 31.2 & 96.7 & \textbf{45.4} & 52.4 & 26.2 & \reach \textbf{52.7} & 69.4 & 42.4 & \reach \textbf{70.0} & 85.2 & 63.2 & \textbf{85.0} \\
 & \piModel~\cite{wang2026pi3} & 77.7 & 143.0 & \reach \textbf{54.9} & 28.2 & 13.1 & \reach \textbf{48.0} & 45.0 & 24.1 & \reach \textbf{64.9} & 65.5 & 40.9 & \reach \textbf{81.0} \\
\midrule
\multirow{4}{*}{\rotatebox[origin=c]{90}{SK3D}} & VGGT~\cite{wang2025vggt} & 0.35 & 2.31 & \reach \textbf{0.25} & 70.0 & 40.9 & \reach \textbf{89.0} & 84.5 & 59.4 & \reach \textbf{94.4} & 94.8 & 79.0 & \reach \textbf{98.1} \\
 & DA3~\cite{lin2026da3} & 0.27 & 4.67 & \textbf{0.46} & 84.2 & 30.9 & \reach \textbf{89.4} & 91.9 & 43.4 & \reach \textbf{94.3} & 97.3 & 60.8 & \reach \textbf{97.5} \\
 & \omegaModel~\cite{wang2026vggtomega} & 0.26 & 3.78 & \textbf{0.26} & 77.1 & 36.2 & \reach \textbf{87.9} & 88.4 & 53.9 & \reach \textbf{93.9} & 96.1 & 73.7 & \reach \textbf{97.9} \\
 & \piModel~\cite{wang2026pi3} & 0.42 & 5.61 & \reach \textbf{0.30} & 65.6 & 18.4 & \reach \textbf{83.8} & 81.7 & 32.2 & \reach \textbf{91.7} & 93.9 & 55.0 & \reach \textbf{97.2} \\
\bottomrule
\end{tabular*}

\end{table*}

\begin{table}[t]
\centering
\caption{\textbf{Adapters also recover depth and 3D point maps.} We evaluate (a) scale-aligned depth (AbsRel) and (b) point map reconstruction (Overall, averaging accuracy and completeness, in LightCity GT units $\times100$ and SK3D mm). Our adapters consistently improve \multi\ predictions (\textbf{bold}), frequently reaching or surpassing the native \same\ (\reachtext{shaded}).}
\label{tab:geometry}
\footnotesize
\resizebox{\linewidth}{!}{\setlength{\tabcolsep}{3pt}\renewcommand{\arraystretch}{0.88}
\begin{tabular}{@{}c l ccc ccc@{}}
\toprule
 & & \multicolumn{3}{c}{(a) Depth AbsRel $\downarrow$} & \multicolumn{3}{c}{(b) Point Map Overall $\downarrow$} \\
\cmidrule(lr){3-5}\cmidrule(lr){6-8}
 & & \same & \multicolumn{2}{c}{\multi} & \same & \multicolumn{2}{c}{\multi} \\
\cmidrule(lr){4-5}\cmidrule(lr){7-8}
 & Model & Native & Native & Adapted & Native & Native & Adapted \\
\midrule
\multirow{4}{*}{\rotatebox[origin=c]{90}{LightCity}} & VGGT~\cite{wang2025vggt} & 0.102 & 0.119 & \reach \textbf{0.055} & 8.32 & 10.93 & \reach \textbf{4.53} \\
 & DA3~\cite{lin2026da3} & 0.034 & 0.057 & \textbf{0.038} & 3.80 & 9.35 & \reach \textbf{3.58} \\
 & \omegaModel~\cite{wang2026vggtomega} & 0.052 & 0.056 & \reach \textbf{0.045} & 4.36 & 6.68 & \reach \textbf{3.90} \\
 & \piModel~\cite{wang2026pi3} & 0.072 & 0.073 & \reach \textbf{0.046} & 5.90 & 8.52 & \reach \textbf{4.24} \\
\midrule
\multirow{4}{*}{\rotatebox[origin=c]{90}{SK3D}} & VGGT~\cite{wang2025vggt} & 0.0085 & 0.0113 & \reach \textbf{0.0051} & 1.70 & 2.90 & \reach \textbf{1.50} \\
 & DA3~\cite{lin2026da3} & 0.0092 & 0.0183 & \reach \textbf{0.0050} & 1.85 & 5.98 & \reach \textbf{1.51} \\
 & \omegaModel~\cite{wang2026vggtomega} & 0.0082 & 0.0141 & \reach \textbf{0.0063} & 1.85 & 4.51 & \reach \textbf{1.67} \\
 & \piModel~\cite{wang2026pi3} & 0.0096 & 0.0170 & \reach \textbf{0.0054} & 1.85 & 4.44 & \reach \textbf{1.63} \\
\bottomrule
\end{tabular}
}
\vspace{-5pt}
\end{table}

\myparagraph{(I) Where to Adapt.}
We aim to correct patch attention within each backbone's \emph{recovery hotspot}, identified by the restoration experiments in \cref{sec:diagnosis}. Inside the hotspot, patch Q/K/V restoration in global attention layers recovers much more of the pose gap than in frame attention layers (\cref{sec:component}), which attend only within each view. We therefore attach adapters to the global attention layers of the \emph{recovery hotspot}, as marked in \cref{fig:diagnosis}(a).

\myparagraph{(II) How to Adapt.}
Within each global attention layer of the \emph{recovery hotspot}, we use a lightweight adapter that corrects patch Q/K/V while keeping the backbone frozen.
As in \cref{fig:method}(b), it compresses each patch vector into a bottleneck and projects it back as a residual correction.
Let $z \in \mathbb{R}^{C}$ denote a patch token's Q, K, or V, with heads concatenated after any backbone normalization~\cite{dehghani2023vit22b} and rotary embedding~\cite{su2024roformer}.
The adapter computes the {corrected patch Q/K/V token} $z' = z + U\,\mathrm{GELU}(Dz + a) + u$, where $D \in \mathbb{R}^{r \times C}$ and $U \in \mathbb{R}^{C \times r}$ are projection matrices of rank $r$, and $a$ and $u$ are biases.
Camera and register tokens, where present, bypass the adapters but can attend to the corrected patch keys and values.
Initializing $U$ and $u$ to zero ensures the adapted model initially reproduces the native model.

\myparagraph{(III) How to Train.}
{Building on our observation that restoring \same\ patch Q/K/V recovers pose accuracy (\cref{sec:diagnosis}), we train the adapters to bring \multi\ patch Q/K/V closer to their \same\ counterparts.}
For paired inputs with identical scenes and cameras, the frozen backbone without adapters processes \same\ images as the teacher, while the adapted backbone processes \multi\ images as the student.
We compute a smooth-L1 loss $\mathcal{L}_\text{feat}$ between post-adapter patch Q/K/V and their detached teacher counterparts at each adapted global attention layer (\cref{fig:method}(a)).
Since feature matching alone does not ensure accurate geometry, $\mathcal{L}_\text{geo}$ supervises the frozen heads' predictions with geodesic rotation and translation-direction angular errors for relative poses, plus a scale-aligned log-depth loss when depth GT is available.
Mixed-illumination groups, with some or all views relit, receive both losses.
Uniform-illumination groups receive $\mathcal{L}_\text{geo}$ and a small preservation loss to limit changes from native features and predictions.

\vspace{-10pt}
\section{Experiments}
\label{sec:experiments}

In this section, we first outline our experimental setup (\cref{sec:evaluation}) and evaluate geometric recovery (pose, depth, and point maps) under mixed illumination (\cref{sec:outcomes}). We then analyze adapter placement (\cref{sec:placement}), internal attention shifts (\cref{sec:attention_results}), and cross-dataset generalization (\cref{sec:crossdata}).
Additional details are provided in the supplementary.

\subsection{Experimental Settings}
\label{sec:evaluation}
\myparagraph{Datasets.}
Each input group contains eight views of the same scene. For LightCity~\cite{wang2025lightcity}, we train on three areas (2,048 groups) and evaluate on the remaining two (64 groups). For SK3D~\cite{voynov2023multisensor}, we train on 85 objects (255 groups) and evaluate on the remaining 22 objects (66 groups). We additionally evaluate on 90 groups from 45 WildCity~\cite{furutani2026wild3r} scenes to assess cross-dataset generalization, without using WildCity for adapter training.

\myparagraph{Implementation Details.}
We train the rank-128 Q/K/V adapters within the \emph{recovery hotspot} for 2,500 steps using AdamW with learning rate $10^{-4}$, a 125-step warm-up, and cosine decay.
Each batch contains eight groups, equally split between LightCity and SK3D, with 75\% under mixed illumination and 25\% under uniform illumination.

\begin{figure}[t]
\centering
\includegraphics[width=\linewidth]{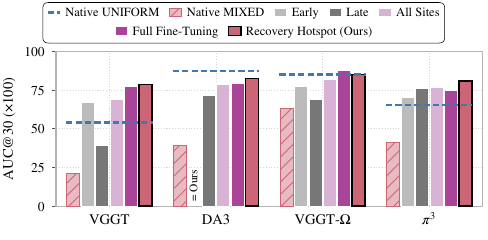}
\caption{\textbf{Comparison of adaptation strategies under mixed illumination on LightCity~\cite{wang2025lightcity}.} While dashed lines denote the native \same, adapting only the recovery hotspot consistently outperforms other adapter placements (\textit{Early}, \textit{Late}, \textit{All Sites}) and rivals Full Fine-Tuning in $\text{AUC@30}$ ($\times 100$).
}

\label{fig:position}
\end{figure}

\begin{figure*}[t]
\centering
\includegraphics[width=\textwidth]{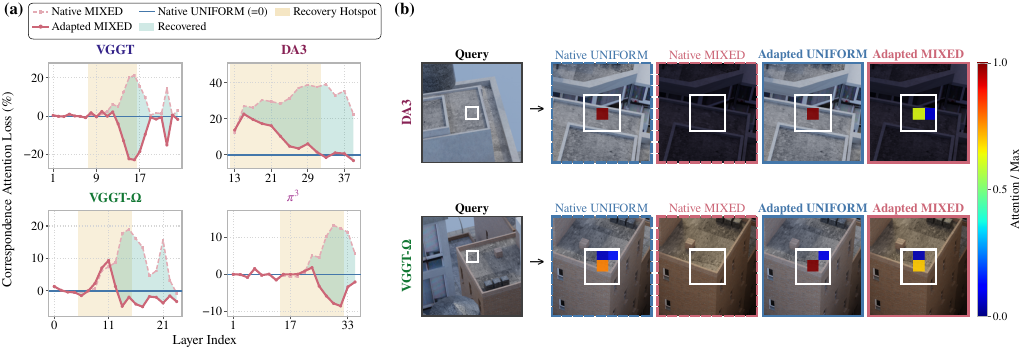}
\vspace{-20pt}
\caption{\textbf{Adapters bring attention back to correspondences.}
(a) On the LightCity~\cite{wang2025lightcity} test split, attention loss near SfM correspondences relative to native \same\ (lower is better) decreases through the \emph{recovery hotspot} after adaptation. (b) Visualization of attention maps. White boxes mark the query patch and its correspondence, where attention fades under native \multi\ and returns after adaptation.
}
\label{fig:attention}
\end{figure*}

\begin{figure}[t]
\centering
\includegraphics[width=\columnwidth]{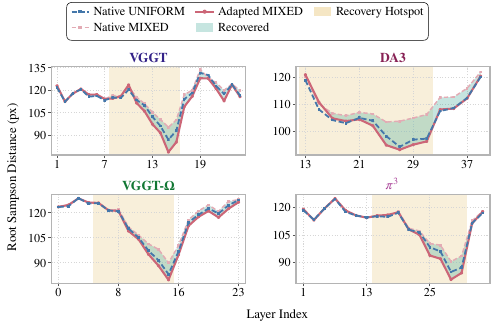}
\caption{\textbf{Adapters make attention-selected matches more epipolar-consistent.} Mean root Sampson distance of each query patch's top-attended target patch to its epipolar line under the GT fundamental matrix, per global attention layer on LightCity~\cite{wang2025lightcity}. Lower is better. Green fill marks where adapted \multi\ is lower than native \multi, and yellow marks the \emph{recovery hotspot}.
}
\label{fig:attn_epipolar}
\end{figure}

\subsection{Main Results}
\label{sec:outcomes}
\myparagraph{Camera Pose Estimation.}
\cref{tab:results} reports camera pose performance on LightCity and SK3D using standard metrics (AUC@5/10/30 and ATE). On both training domains, our adapters consistently improve all backbones across every metric under mixed illumination, often restoring accuracy to the native \same\ level even though \multi\ inputs are used.
These results validate our central claim that \rev{pose accuracy degraded by mixed illumination} can be effectively \rev{recovered} by lightweight adapters placed \rev{at the diagnostically identified layers}.

\myparagraph{Depth Estimation.}
\cref{tab:geometry}(a) reports AbsRel, the mean relative depth error after per-group scale alignment. On SK3D, with depth supervision, our adapters nearly eliminate the \multi\ penalty across all four backbones, improving accuracy on every object. Crucially, even on LightCity where \textbf{depth is never supervised during adapter training}, \multi\ depth improves across all four backbones and reaches the native \same\ level for VGGT, \omegaModel, and \piModel. Qualitative results are in the supplementary.

\myparagraph{Point Map Estimation.}
\cref{tab:geometry}(b) reports point map reconstruction performance quantitatively. Even \textbf{without point map supervision}, our adapters consistently improve reconstruction across all backbones and datasets. Remarkably, adapted \multi\ surpasses the native \same\ baseline in every setting, demonstrating that our targeted adaptation yields broader geometric gains beyond merely compensating for illumination shifts.

\subsection{Ablation: Where and How Much to Adapt}
\label{sec:placement}
Does it matter where and how much of the backbone we adapt? \cref{fig:position} compares adapting the \emph{recovery hotspot} with earlier and later windows that hold as many adapters, with adaptation at all sites, and with full fine-tuning. Among the adapter placements, adapting the \emph{recovery hotspot} achieves the best accuracy for all four backbones. Later placement hurts VGGT, DA3, and \omegaModel, while earlier placement hurts \piModel\ most. Even adapting all sites yields lower accuracy than adapting the \emph{recovery hotspot} despite several times more parameters and higher computational cost. Full fine-tuning trains every backbone parameter yet stays at or below the hotspot adapters for VGGT, DA3, and \piModel, and exceeds them only for \omegaModel. For DA3, the early window coincides with the \emph{recovery hotspot}. This highlights the value of placing the adapters in the \emph{recovery hotspot}.

\begin{table*}[t]
\centering
\caption{\textbf{Frozen adapters generalize to five \rev{datasets outside adapter training}.} Here \same\ is the input without the illumination change. \textbf{Bold} marks the better of native and adapted under \multi, and \reachtext{shading} marks adapted \multi\ at or beyond native \same.}
\label{tab:crossdata}
\footnotesize
\setlength{\tabcolsep}{0.9pt}
\renewcommand{\arraystretch}{0.9}
\begin{tabular*}{\textwidth}{@{\extracolsep{\fill}}c l ccc ccc ccc ccc@{}}
\toprule
 & & \multicolumn{3}{c}{VGGT~\cite{wang2025vggt}} & \multicolumn{3}{c}{DA3~\cite{lin2026da3}} & \multicolumn{3}{c}{\omegaModel~\cite{wang2026vggtomega}} & \multicolumn{3}{c}{\piModel~\cite{wang2026pi3}} \\
\cmidrule(lr){3-5}\cmidrule(lr){6-8}\cmidrule(lr){9-11}\cmidrule(lr){12-14}
 & & \same & \multicolumn{2}{c}{\multi} & \same & \multicolumn{2}{c}{\multi} & \same & \multicolumn{2}{c}{\multi} & \same & \multicolumn{2}{c}{\multi} \\
\cmidrule(lr){4-5}\cmidrule(lr){7-8}\cmidrule(lr){10-11}\cmidrule(lr){13-14}
 & Dataset & {\scriptsize Native} & {\scriptsize Native} & {\scriptsize Adapted} & {\scriptsize Native} & {\scriptsize Native} & {\scriptsize Adapted} & {\scriptsize Native} & {\scriptsize Native} & {\scriptsize Adapted} & {\scriptsize Native} & {\scriptsize Native} & {\scriptsize Adapted} \\
\midrule
\multirow{5}{*}{\rotatebox{90}{\scriptsize\shortstack{Camera Pose\\AUC@30$\uparrow$}}} & WildCity~\cite{furutani2026wild3r} & 71.3 & 62.6 & \reach \textbf{86.5} & 95.1 & 87.6 & \textbf{93.8} & 86.0 & 80.6 & \reach \textbf{94.3} & 96.2 & 91.0 & \textbf{93.1} \\
 & Aachen Day-Night~\cite{sattler2018benchmarking} & 86.2 & 85.2 & \reach \textbf{86.4} & 89.3 & 83.0 & \textbf{84.4} & 87.2 & 67.0 & \textbf{73.8} & 86.6 & 84.9 & \textbf{86.0} \\
 & CO3Dv2~\cite{reizenstein2021common} & 95.3 & 45.8 & \textbf{56.7} & 95.1 & 51.6 & \textbf{67.9} & 95.4 & 29.4 & \textbf{48.1} & 96.2 & 47.8 & \textbf{55.1} \\
 & ETH3D~\cite{schops2017multi} & 78.7 & 33.3 & \textbf{45.7} & 79.0 & 31.3 & \textbf{53.9} & 92.7 & 44.5 & \textbf{59.9} & 82.0 & 32.0 & \textbf{44.7} \\
 & RealEstate10K~\cite{zhou2018stereo} & 74.2 & 51.3 & \textbf{55.8} & 88.3 & 59.6 & \textbf{76.3} & 88.1 & 60.7 & \textbf{67.5} & 87.3 & 55.3 & \textbf{62.2} \\
\midrule
\multirow{5}{*}{\rotatebox{90}{\scriptsize\shortstack{Point Map\\Overall$\downarrow$}}} & WildCity~\cite{furutani2026wild3r} (m) & 0.57 & 0.64 & \reach \textbf{0.31} & 0.16 & 0.24 & \reach \textbf{0.16} & 0.36 & 0.41 & \reach \textbf{0.20} & 0.15 & 0.21 & \textbf{0.17} \\
 & Aachen Day-Night~\cite{sattler2018benchmarking} ($\times100$) & 1.34 & 1.28 & \reach \textbf{1.13} & 1.21 & 1.30 & \textbf{1.28} & 0.89 & 0.98 & \textbf{0.97} & 1.00 & \textbf{0.97} & \reach 0.99 \\
 & CO3Dv2~\cite{reizenstein2021common} ($\times100$) & 1.63 & 4.62 & \textbf{3.58} & 1.62 & 3.97 & \textbf{2.94} & 1.84 & 5.10 & \textbf{3.44} & 1.01 & 3.53 & \textbf{2.78} \\
 & ETH3D~\cite{schops2017multi} (m) & 0.333 & 1.075 & \textbf{0.808} & 0.199 & 1.119 & \textbf{0.717} & 0.053 & 0.681 & \textbf{0.571} & 0.087 & 0.635 & \textbf{0.509} \\
 & RealEstate10K~\cite{zhou2018stereo} ($\times100$) & 1.92 & 2.36 & \textbf{2.28} & 1.17 & 1.83 & \textbf{1.50} & 1.35 & 2.11 & \textbf{1.94} & 1.17 & 1.69 & \textbf{1.63} \\
\bottomrule
\footnotesize
\end{tabular*}

\vspace{-10pt}
\end{table*}

\begin{figure*}[!t]
\centering
\includegraphics[width=\textwidth]{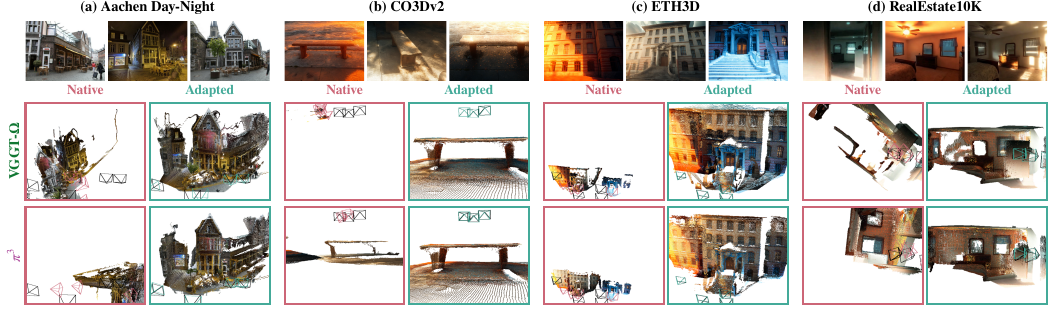}
\caption{\textbf{Qualitative cross-dataset point map estimation.} We evaluate \omegaModel~\cite{wang2026vggtomega} and \piModel~\cite{wang2026pi3} on (a) Aachen Day-Night~\cite{sattler2018benchmarking}, (b) CO3Dv2~\cite{reizenstein2021common}, (c) ETH3D~\cite{schops2017multi}, and (d) RealEstate10K~\cite{zhou2018stereo}. Our adapters achieve strong cross-dataset generalization to benchmarks outside training, improving point map estimation under mixed illumination in nearly all cases.}
\label{fig:crossdata}
\end{figure*}

\subsection{How Do Adapters Change Patch Attention?}
\label{sec:attention_results}
\label{sec:real}
\cref{sec:attention_native} showed that mixed illumination pulls native attention away from known cross-view correspondences around the \emph{recovery hotspots}. We revisit this analysis on the adapted models and ask whether the adapters steer global attention back to \rev{sparse SfM} correspondences.

\myparagraph{Attention to Correspondences.}
\cref{fig:attention}(a) measures this on the LightCity test split. Under \multi, the adapters recover most of the lost correspondence attention over the \emph{recovery hotspot} for all four backbones, and some exceed native \same. \cref{fig:attention}(b) illustrates this recovery in selected heads from DA3 and \omegaModel.
Native \multi\ weakens \rev{SfM} correspondences relative to native \same, whereas our adaptation makes them clearly visible again.

\myparagraph{Epipolar Accuracy of Attended Matches.}
A high attention weight on a correspondence does not imply that the most-attended patch is geometrically valid.
Following Bratuli\'{c} et al.~\cite{bratulic2025geometric}, we treat this top-1 target-view patch as its selected match. Instead of their hit-or-miss score, we measure its \rev{root} Sampson distance under the GT fundamental matrix, a first-order estimate of epipolar error in pixels (see supplementary for details). \cref{fig:attn_epipolar} shows this error on LightCity. Across all four backbones, native \multi\ error is lowest in the second half of the \emph{recovery hotspot}, where the adapted model under \multi\ selects matches closer to the epipolar lines than native \multi\ and even native \same. The adapters thus not only undo illumination damage but \rev{also}, in these layers, make attention more epipolar-consistent than the native model under \same.

\subsection{Cross-Dataset Generalization}
\label{sec:crossdata}

Finally, we evaluate cross-dataset generalization on WildCity~\cite{furutani2026wild3r}, Aachen Day-Night~\cite{sattler2018benchmarking}, CO3Dv2~\cite{reizenstein2021common}, ETH3D~\cite{schops2017multi}, and RealEstate10K~\cite{zhou2018stereo}, which are held out from adapter training. WildCity mixes views from two differently lit renders of each scene and Aachen Day-Night provides real day and night captures, while we relight \multi\ inputs for the remaining datasets using IC-Light~\cite{zhang2025iclight} (see supplementary for details).
Under mixed illumination, our adapters improve pose AUC@30 for every backbone on each held-out dataset and reduce point map error in nearly all cases (\cref{tab:crossdata}). \cref{fig:crossdata} shows representative reconstructions. Performance under uniform illumination is largely preserved (see supplementary).

\section{Conclusion}
\label{sec:conclusion}

In this paper, we show that mixed illumination disrupts geometric consistency in recent feed-forward 3D reconstruction models and identify where the resulting pose errors can be recovered. With the scene and cameras fixed, paired relighting and internal restoration reveal model-specific \emph{recovery hotspots} across four backbones, where restoring patch Q/K/V in global attention layers recovers most of the lost pose accuracy. Complementary attention analysis shows reduced attention to cross-view correspondences under mixed illumination. Guided by these findings, lightweight adapters in global attention layers improve pose, depth, and point maps and transfer to \rev{datasets outside adapter training}, while matched-budget controls support the importance of adapter placement. Together, these results show that diagnosing where pose can be recovered provides an effective guide to improving illumination robustness.

\section*{Acknowledgments}
This work was supported by the University Research Committee (URC) at Emory
University through an Emory URC Research Award.

{
    \small
    \bibliographystyle{ieeenat_fullname}
    \bibliography{main}
}

\end{document}